\documentclass[letterpaper]{article}
\usepackage{aaai2027}
\usepackage{etoolbox}
\makeatletter
\patchcmd{\@maketitle}{Corresponding author\ifaaai@corrmulti{s}\fi.}{Corresponding authors.}{}{\PackageWarning{main}{corresponding-author patch failed}}
\makeatother
\usepackage[hyphens]{url}
\usepackage{graphicx}
\usepackage{natbib}
\usepackage{caption}
\usepackage{booktabs}
\usepackage{multirow}
\usepackage{amsmath}
\usepackage{amssymb}
\newif\ifincludesupplement
\includesupplementtrue

\newcommand{\method}{\texttt{\textbf{CER}}}

\title{CER: Generative Referring Expression Grounding as Compositional Evidence-Guided Ranking}
\author{
    Jiaqi Wu\textsuperscript{\rm 1}\equalcontrib,
    Jianhua Liu\textsuperscript{\rm 2}\equalcontrib,
    Kangqing Shen\textsuperscript{\rm 1},
    Lixu Wang\textsuperscript{\rm 3}\corresponding,
    Chengxi Hu\textsuperscript{\rm 4},
    Liming Wu\textsuperscript{\rm 4},
    Jing Liu\textsuperscript{\rm 5}\corresponding
}
\affiliations{
    \textsuperscript{\rm 1}Tsinghua University\\
    \textsuperscript{\rm 2}University of Chinese Academy of Sciences\\
    \textsuperscript{\rm 3}The Chinese University of Hong Kong, Shenzhen\\
    \textsuperscript{\rm 4}China University of Mining and Technology-Beijing\\
    \textsuperscript{\rm 5}Fudan University\\
    wujiaqi@mail.tsinghua.edu.cn, liujianhua1000@gmail.com, shenkq@mail.tsinghua.edu.cn, wanglixu@cuhk.edu.cn,\\
    chenxy\_hu@163.com, BQT2410404005@student.cumtb.edu.cn, jingliu19@fudan.edu.cn
}

\begin{document}
\maketitle

\begin{abstract}
Referring expression comprehension localizes the image region that jointly satisfies a natural-language description. Existing proposal-based visual grounding methods typically feed the complete expression together with all candidate regions into a vision--language model and compress each candidate into a single matching score. When the expression contains multiple interdependent conditions, however, these conditions compete within a single forward decision: the model may base its prediction on only a few salient cues without explicitly verifying the remaining conditions. We term this issue the \emph{condition competition bottleneck}. We propose a \underline{C}ompositional \underline{E}vidence-Guided \underline{R}anking (\method) framework for MLLM-based referring expression grounding. It builds a compact target-category shortlist, evaluates every candidate against each parsed condition, and aggregates the resulting evidence with a global gradient-boosted tree ranker. Across FineCops and two Cops-Ref splits, our framework with a smaller grounding backbone outperforms Qwen3.6-35B-A3B by 4.34--7.27 points. On Ref-Adv, it achieves higher accuracy than both Qwen3-VL-4B-Thinking and Qwen3-VL-8B-Thinking without relying on lengthy reasoning traces. These results show that structured candidate-level evidence enables more reliable compositional visual grounding than longer implicit reasoning.
\end{abstract}

\section{Introduction}

Referring expression comprehension (REC) aims to localize the image region described by a natural-language expression. Although performance on standard RefCOCO-family benchmarks~\cite{yu2016refcocoplus,mao2016refcocog} is approaching saturation~\cite{dong2026refadv,li2026groundingme}, recent datasets increasingly emphasize more challenging compositional expressions involving same-category distractors, fine-grained attributes, reference objects, spatial or multi-hop relations, ordinality, and negation~\cite{chen2020copsref,zeng2024arpgrounding,liu2024finecops,dong2026refadv,li2026groundingme}. In such cases, recognizing the target category is insufficient; the selected instance must satisfy all conditions in the expression.

The proposal-and-selection paradigm has become an important direction for MLLM-based REC~\cite{ma2024groma,fu2025wedetect,kang2026vgent}. Rather than requiring an MLLM to generate precise coordinates directly, this paradigm first produces candidate regions and then exploits the semantic understanding of the MLLM to identify the referred instance. Groma~\cite{ma2024groma}, WeDetect-Ref~\cite{fu2025wedetect}, and VGent~\cite{kang2026vgent}  instantiate this paradigm through different grounding interfaces. Once the target is covered by the proposal set, the main challenge shifts from proposal recall to fine-grained discrimination among plausible candidates.

Existing proposal-based MLLM grounding methods typically process the complete expression and all candidate regions in a single forward pass, compressing each candidate representation into one holistic matching score. To examine whether this decision process sufficiently uses all conditions in a complex expression, we conduct a condition-coverage diagnostic in Figure 1(a). As the number of parsed condition groups increases from two to five, full coverage@0.10 drops from 94.30\% to 19.05\% for Qwen Thinking, from 64.67\% to 0\% for WeDetect, and from 53.56\% to 0\% for Rex-Omni. These results show that single-pass holistic scoring cannot reliably process every condition, and that the problem becomes more severe as the number of conditions increases.

\begin{figure*}[t]
\centering
\includegraphics[width=\textwidth]{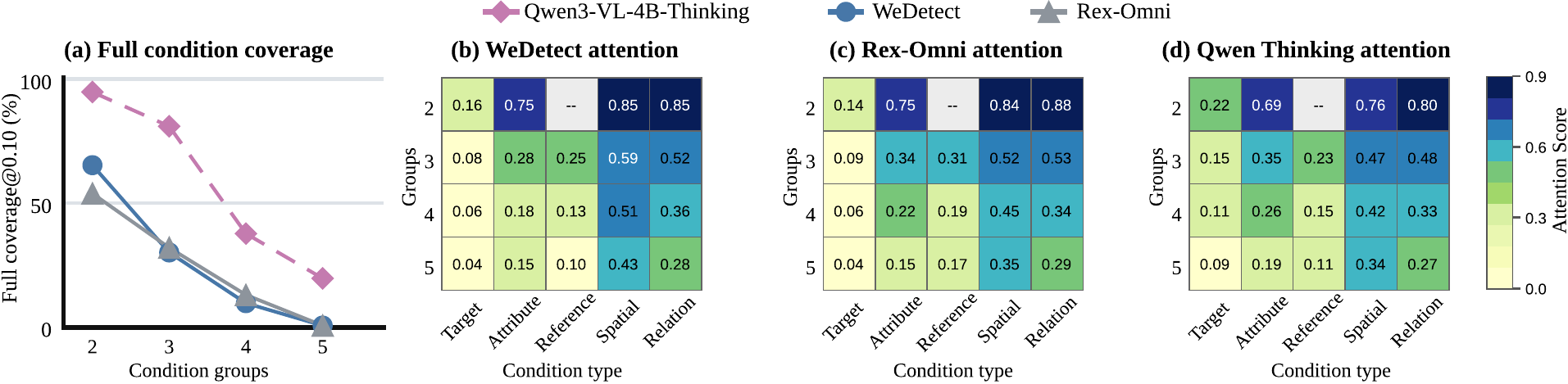}
\caption{Condition-coverage diagnostic on Ref-Adv. (a) Full coverage@0.10 requires every parsed condition group to receive at least 10\% of final decision-token attention. Qwen Thinking uses a 128-token reasoning budget before coordinate output.  (b--d) Mean attention share by condition type for WeDetect, Rex-Omni, and Qwen Thinking, respectively, where the attention score denotes the normalized attention proportion obtained by each condition category. Attention is measured on original-query tokens and is diagnostic, not causal or numerically equivalent to our explicit execution metric.}
\label{fig:motivation-coverage}
\end{figure*}

Further analysis in Figures 1(b), 1(c), and 1(d) reveals increasingly imbalanced attention across conditions, suggesting that a few salient conditions may dominate candidate selection while weaker constraints remain underused. We term this phenomenon the condition competition bottleneck. When multiple interdependent conditions are compressed into a single holistic decision, they compete in their contributions to the final prediction. The model may therefore rely on a few salient cues, leading to systematic errors when subtle conditions are essential for disambiguation. Longer chain-of-thought reasoning likewise cannot ensure that every condition contributes to candidate discrimination. The thinking model in Figure 1(a) still exhibits insufficient condition coverage, and challenging grounding benchmarks report only limited gains from longer reasoning traces~\cite{li2026groundingme}. The central challenge is therefore to ensure that individual conditions effectively contribute to candidate discrimination while preserving the joint semantics of the complete expression.

To address this challenge, we introduce a \underline{C}ompositional \underline{E}vidence-Guided \underline{R}anking (\method) framework for MLLM-based referring expression grounding. The \method{} first constructs a compact target-aware candidate shortlist and then evaluates every candidate against each condition in the query, decomposing a complex grounding decision into simpler condition-level visual evaluations. The resulting condition-level evidence measures how strongly each candidate satisfies each condition, while holistic evidence from the complete expression provides complementary information. Finally, departing from conventional generative decoding, we employ a query-wise gradient-boosted tree ranker as the MLLM’s task-specific decision head. Unlike holistic MLLM attention, which may assign imbalanced contributions across conditions, the tree ranker treats each condition-level evidence signal as an independent feature and learns their contributions and interactions under a ranking objective. In the \method{} framework, single-condition reasoning is performed by the MLLM Transformer blocks, while the tree-based ranking head integrates the condition-level evidence and makes the final decision, replacing sequential answer generation with candidate ranking. On FineCops and two Cops-Ref splits, \method{} outperforms Qwen3.6-35B-A3B by 4.34--7.27 accuracy points. On Ref-Adv, \method{} achieves 60.95\% accuracy, compared with 56.13\% for Qwen3-VL-4B-Thinking. These results demonstrate the effectiveness of our framework for compositional visual grounding. Main contributions are:
\begin{itemize}
    \item We diagnose the condition competition bottleneck in proposal-based MLLM grounding and show that increasing condition complexity is accompanied by declining condition coverage and grounding accuracy.
    \item We introduce a Compositional Evidence-Guided Ranking (\method{}) framework that combines target-aware candidate construction, condition-level visual evaluation, and holistic full-expression evidence.
    \item We employ a query-wise gradient-boosted tree ranker as the MLLM’s task-specific decision head, enabling effective integration of condition-level evidence and efficient candidate ranking. Extensive experiments demonstrate \method{}'s consistent improvements over direct grounding and thinking-based baselines, and over larger MLLMs on FineCops and Cops-Ref.
\end{itemize}

\section{Related Work}

\subsection{Compositional Referring Expression Comprehension}

Compositional REC requires a prediction to satisfy multiple attributes, relations, reference objects, and exclusions rather than merely identify the target category. Recent benchmarks, including Cops-Ref, ARP, FineCops-Ref, Ref-Adv, and GroundingME, target challenging settings with same-category distractors, multi-hop relations, negation, and rejection, exposing persistent limitations of existing models~\cite{chen2020copsref,zeng2024arpgrounding,liu2024finecops,dong2026refadv,li2026groundingme}. Earlier modular models separated subject, location, and relation cues~\cite{yu2018mattnet}; subsequent methods introduced iterative visual--linguistic verification~\cite{yang2022verification}, executable spatial reasoning~\cite{chen2025coderelation}, and neuro-symbolic operator verification~\cite{park2026viro}. Binary Verification instead evaluates candidate hypotheses with verbal True/False judgments~\cite{hu2026binaryverification}. While introducing explicit compositional reasoning, many methods rely on discrete execution, hard decisions, or verbal verification rather than preserving continuous evidence across candidates~\cite{yang2022verification,chen2025coderelation,park2026viro,hu2026binaryverification}. Our method retains soft candidate-level evidence for every parsed condition and combines it with holistic full-expression evidence through learned ranking.

\begin{figure*}[t!]
\centering
\includegraphics[width=\textwidth]{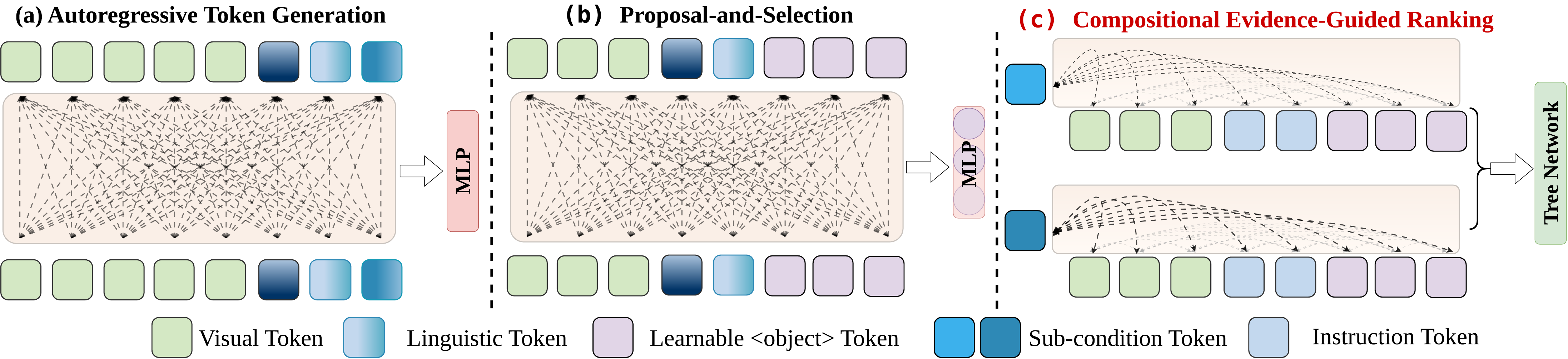}
\caption{Overview of our explicit condition-wise evidence framework. A region proposer returns $M=100$ category-agnostic boxes, and a textual query-only parser rewrites the expression into a target phrase and typed conditions without making any visual decision; target retrieval keeps a top-$K=10$ shortlist. A single shared compact grounding model then reasons by \emph{token attention}: each candidate is an object token that attends over the image-region tokens and the condition textual query, producing for every condition (and the holistic query) a soft distribution over candidates, with no candidate hard-deleted. }
\label{fig:method-overview}
\end{figure*}

\subsection{LLM Visual Grounding}

Grounded LLMs~\cite{liu2023llava,bai2025qwen3vl} extend visual grounding from direct box regression and cross-modal detection to open-vocabulary region reasoning~\cite{liu2023groundingdino}. Groma represents localized regions as visual tokens~\cite{ma2024groma}; WeDetect-Ref retrieves and classifies WeDetect-Uni proposals~\cite{fu2025wedetect}; Rex-Omni autoregressively predicts target points~\cite{jiang2025rexomni}; and VGent separates MLLM reasoning from proposal decoding~\cite{kang2026vgent}. Agentic grounding further converts detector descriptions into language-model reasoning traces~\cite{luo2026groundingagent}. While these methods improve region interfaces or reasoning flexibility, candidate selection generally remains a holistic full-query decision or a generated answer, without requiring every condition to be visually tested for every plausible instance. We preserve the reusable proposal interface, but replace monolithic selection with target-aware shortlisting, candidate-by-condition scoring, and a query-wise decision forest.

\section{Method}

\subsection{Problem Formulation}

We consider proposal-based MLLM grounding. Given an image $I$ and a referring expression $q$, a proposal generator produces
\begin{equation}
\mathcal{B}=\{(b_i,o_i)\}_{i=1}^{M},
\end{equation}
where $b_i$ and $o_i$ denote the $i$-th candidate box and its objectness score. A text parser decomposes $q$ into a target phrase $q_t$ and $J$ typed conditions:
\begin{equation}
D(q)=\left(q_t,\mathcal{C}\right),\qquad
\mathcal{C}=\{(u_j,\tau_j,\pi_j)\}_{j=1}^{J},
\end{equation}
where $u_j$, $\tau_j$, and $\pi_j$ denote the condition query, semantic type, and polarity, respectively, with $\pi_j\in\{+1,-1\}$.

Let $S_{\theta}(I,\mathcal{B},p)\in\mathbb{R}^{M}$ denote an MLLM region scorer conditioned on prompt $p$. Conventional methods compress the complete expression into one holistic score per candidate and predict
\begin{equation}
\hat b_{\mathrm{hol}}
=
\arg\max_{b_i\in\mathcal{B}}
\left[S_{\theta}(I,\mathcal{B},p(q))\right]_i.
\end{equation}
We instead formulate grounding as a compositional query-wise candidate evidence-guided ranking framework (named \textbf{CER}). For each candidate $b_i$, we obtain condition-wise evidence $\mathbf{e}_i=[e_{i1},\ldots,e_{iJ}]$ and holistic evidence $h_i$, and predict
\begin{equation}
    b^*
    =
    \arg\max_{b_i\in\mathcal{B}_K}
    R\left(\mathbf{e}_i,h_i\right),
\end{equation}
where $R(\cdot)$ learns the relative ordering of candidates within each query. This formulation preserves full-expression compatibility while allowing each parsed condition to contribute separately to candidate selection.

\subsection{Coarse Target Discovery}

The initial proposal set~\cite{ren2015fasterrcnn,lin2017fpn,carion2020detr,liu2023groundingdino} provides high target recall but contains many regions irrelevant to the referring expression. Directly using the full set $\mathcal{B}$ for subsequent condition-wise evaluation introduces substantial noise and hinders fine-grained comparison among plausible candidates. We therefore first construct a compact target-aware shortlist.

The textual query parser decomposes the referring expression $q$ into a target phrase $q_t$ and a condition set $\mathcal{C}$:
\begin{equation}
D(q)=\left(q_t,\mathcal{C}\right).
\end{equation}
This step performs textual query parsing only and makes no visual judgment. We then score the initial candidates using the target phrase:
\begin{equation}
\mathbf{s}^{(1)}
=
S_{\theta_1}\left(I,\mathcal{B},p(q_t)\right),
\end{equation}
where $S_{\theta_1}$ denotes the region scorer and $p(q_t)$ is the grounding prompt constructed from $q_t$. The top-$K$ candidates are retained:
\begin{equation}
\mathcal{B}_K
=
\operatorname{TopK}_{b_i\in\mathcal{B}}
s_i^{(1)}.
\end{equation}

This stage removes regions clearly inconsistent with the target identity while preserving multiple plausible same-category instances for subsequent condition-wise discrimination. Its output is a target-aware candidate shortlist rather than the final prediction.

\subsection{Structural Evidence Modeling}

\paragraph{Condition-Wise Reasoning.}
Given the target-aware shortlist $\mathcal{B}_K$ and the parsed condition set
\begin{equation}
    \mathcal{C}
    =
    \left\{
    (u_j,\tau_j,\pi_j)
    \right\}_{j=1}^{J},
\end{equation}
the original referring expression is decomposed into a collection of condition queries. Each query $u_j$ preserves the target identity while specifying an individual constraint, such as \texttt{the boy riding a horse} or \texttt{the boy ahead of the white truck}. We independently evaluate each condition using a small MLLM, as these isolated constraints typically require only focused visual reasoning. For condition $u_j$, the model receives the following prompt:
\begin{quote}
\small
\ttfamily
User: \\
<image> \\
Please detect ``$\{u_j\}$'' in the image \\[2pt]
Assistant: \\
<object><object> $\cdots$ <object>
\end{quote}
where the $K$ object tokens correspond to the $K$ candidates in $\mathcal{B}_K$. Based on this prompt, the correspondence between the candidates and condition $u_j$ is progressively modeled through $N$ Transformer blocks:
\begin{equation}
    \mathbf{H}_{j}^{(N)}
    =
    \mathcal{T}_{N}
    \circ
    \mathcal{T}_{N-1}
    \circ
    \cdots
    \circ
    \mathcal{T}_{1}
    \left(
    \mathbf{H}_{j}^{(0)}
    \right),
\end{equation}
where $\mathbf{H}_{j}^{(0)}$ denotes the input token sequence constructed from the image, the condition prompt, and the $K$ candidate-specific object tokens, and $\mathcal{T}_{n}$ denotes the $n$-th Transformer block. We extract the final token representation as
\begin{equation}
    \mathbf{z}_{j}
    =
    \left[
    \mathbf{H}_{j}^{(N)}
    \right]_{\mathrm{final}}.
\end{equation}

\paragraph{Token-to-Evidence Mapping.}
The final token representation $\mathbf{z}_j$ is projected into the matching scores of all $K$ candidates under condition $u_j$:
\begin{equation}
    \mathbf{e}_{:j}
    =
    \psi\left(\mathbf{z}_j\right)
    =
    \left[
    e_{1j},
    e_{2j},
    \ldots,
    e_{Kj}
    \right]^{\top}
    \in
    \mathbb{R}^{K},
\end{equation}
where $\psi(\cdot)$ denotes a fully connected projection and $e_{ij}$ measures the evidence supporting candidate $b_i$ under condition $u_j$. Repeating this process over all $J$ conditions yields the candidate--condition evidence matrix
\begin{equation}
    \mathbf{E}
    =
    \begin{bmatrix}
        e_{11} & e_{12} & \cdots & e_{1J} \\
        e_{21} & e_{22} & \cdots & e_{2J} \\
        \vdots & \vdots & \ddots & \vdots \\
        e_{K1} & e_{K2} & \cdots & e_{KJ}
    \end{bmatrix}
    \in
    \mathbb{R}^{K\times J}.
\end{equation}
Each row characterizes one candidate across all conditions, whereas each column compares all candidates with respect to the same condition.

Since scores produced under different condition prompts may exhibit different numerical scales, we normalize the evidence within each condition:
\begin{equation}
    \bar{e}_{ij}
    =
    \frac{
        e_{ij}-\mu_j
    }{
        \sigma_j+\epsilon
    },
\end{equation}
where $\mu_j$ and $\sigma_j$ denote the mean and standard deviation of the $K$ candidate scores associated with condition $u_j$. The resulting continuous evidence avoids premature hard elimination and preserves the relative support of every condition for subsequent query-wise ranking.

\begin{figure}[!t]
  \setcounter{figure}{2}
  \centering
  \includegraphics[width=\columnwidth,height=9cm]{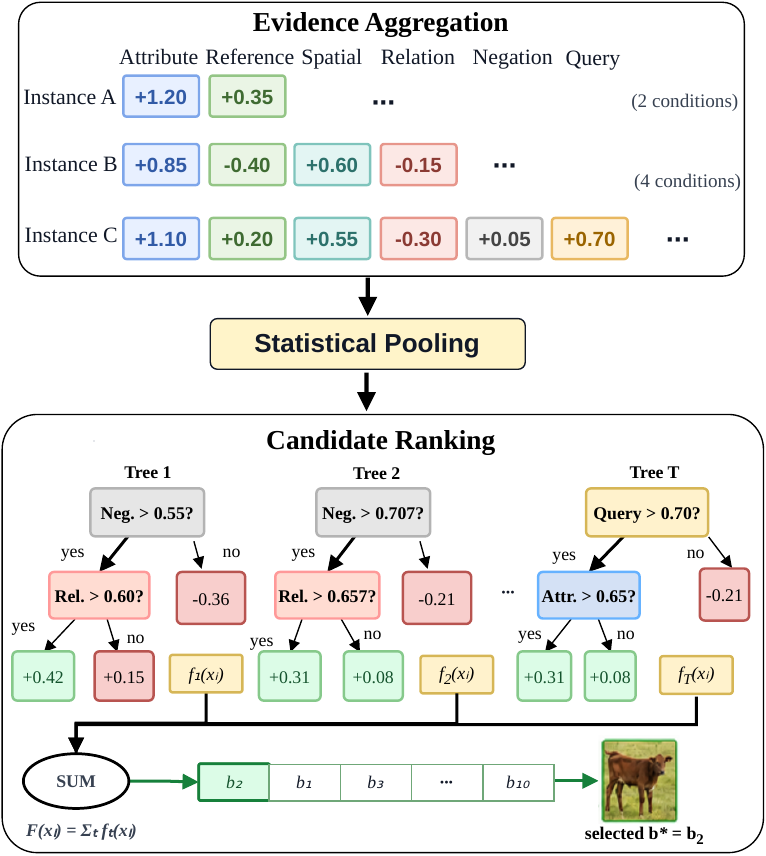}
  \caption{Evidence aggregation and query-wise candidate ranking. Condition-level evidence, organized by semantic type, and holistic query evidence are statistically pooled into fixed-dimensional features for each candidate. A LightGBM decision forest then scores and ranks the candidates, selecting the highest-scoring box.}
  \label{fig:evidence}
\end{figure}

\subsection{Evidence Aggregation and Candidate Ranking}

\paragraph{Holistic Evidence.}
To complement condition-wise reasoning, we follow the same reasoning pipeline while replacing the individual condition query $u_j$ with the complete referring expression $q$, yielding holistic matching scores $\mathbf{h}=[h_1,\ldots,h_K]^{\top}$ for all candidates. Here, $h_i$ measures the overall compatibility between candidate $b_i$ and the complete expression, thereby preserving the joint semantics among multiple conditions.

\paragraph{Evidence Aggregation.}
Although candidate ranking is performed within each referring expression, a shared ranker is jointly learned from candidate groups across many training queries. Since different queries contain different numbers and combinations of conditions, their raw condition-evidence sets have variable sizes and cannot be directly represented by a unified tabular feature schema.

For candidate $b_i$, we organize its condition-wise evidence according to the condition type $\tau_j$ and polarity $\pi_j$:
\begin{equation}
    \mathcal{E}_i
    =
    \left\{
    \left(
    \bar{e}_{ij},
    \tau_j,
    \pi_j
    \right)
    \right\}_{j=1}^{J}.
\end{equation}
A set aggregation operator $\mathcal{A}(\cdot)$ then converts the variable-sized evidence set into a fixed-dimensional, type-aligned candidate representation:
\begin{equation}
    \mathbf{a}_i
    =
    \mathcal{A}
    \left(
    \mathcal{E}_i
    \right).
\end{equation}
Specifically, $\mathcal{A}(\cdot)$ extracts statistics such as the minimum, mean, maximum, candidate rank, and high-confidence support over all conditions and within individual semantic types. This design prevents a critical spatial or relational constraint from being obscured by the simple averaging of other high-scoring conditions. The aggregated condition-wise evidence $\mathbf{a}_i$ and holistic evidence $h_i$ serve as the principal discriminative signals for candidate ranking, while their relative contributions are learned by the subsequent ranker. Figure~\ref{fig:evidence} illustrates this evidence aggregation and query-wise ranking process.

\paragraph{Candidate Ranking.}
Let $\mathbf{x}_i$ denote the resulting fixed-dimensional ranking representation of candidate $b_i$. We employ LightGBM LambdaRank Tree~\cite{ke2017lightgbm,burges2006lambdarank} to learn the relative ordering of candidates associated with the same referring expression. During training, the $K$ candidates of each expression form one ranking group, and candidates whose intersection-over-union with the ground-truth box is at least $0.5$ are assigned positive relevance. The ranking objective is
\begin{equation}
    \mathcal{L}_{\mathrm{rank}}
    =
    \sum_q
    \sum_{(i,k)\in\Omega_q}
    \Delta\mathrm{NDCG}_{ik}
    \,
    \ell_{ik},
\end{equation}
where
\begin{equation}
    \ell_{ik}
    =
    \log
    \left(
    1+
    \exp
    \left[
    -F(\mathbf{x}_i)
    +
    F(\mathbf{x}_k)
    \right]
    \right).
\end{equation}
Here, $\Omega_q$ denotes the set of positive--negative candidate pairs associated with expression $q$, $F(\cdot)$ is the shared ranking function, and $\Delta\mathrm{NDCG}_{ik}$ measures the change in Normalized Discounted Cumulative Gain caused by exchanging candidates $b_i$ and $b_k$, with greater emphasis on the top-ranked positions. Although pairwise comparisons are restricted to candidates within the same query, the ranking function is jointly learned across all training queries.

At inference, the candidate with the highest ranking score is selected:
\begin{equation}
    b^*
    =
    \arg\max_{b_i\in\mathcal{B}_K}
    F\left(\mathbf{x}_i\right).
\end{equation}
The ranker therefore learns how condition-wise and holistic evidence should jointly influence the relative ordering of candidates under different referring expressions.

\begin{table*}[t]
\centering
\scriptsize
\setlength{\tabcolsep}{3.1pt}
\begin{tabular*}{\textwidth}{@{\extracolsep{\fill}}lrrrrrrrrrrr@{}}
\toprule
& \multicolumn{4}{c}{FineCops} & \multicolumn{4}{c}{Ref-Adv} & \multicolumn{1}{c}{Cops-Ref val} & \multicolumn{1}{c}{Cops-Ref test} & \multirow{2}{*}{Overall} \\
\cmidrule(lr){2-5}\cmidrule(lr){6-9}\cmidrule(lr){10-10}\cmidrule(lr){11-11}
Method & Low-level & Mid-level & High-level & All
& Low-level & Mid-level & High-level & All & All & All & \\
\midrule
Qwen3.6-35B-A3B
& \underline{83.43}
& \underline{74.74}
& 81.10
& \underline{79.30}
& \textbf{71.23}
& \textbf{61.28}
& \underline{55.60}
& \textbf{63.05}
& \underline{69.50}
& \underline{73.37}
& \underline{72.90} \\

Qwen3-VL-4B-Thinking
& 79.95
& 70.08
& 78.33
& 75.63
& 61.25
& 56.77
& 47.88
& 56.13
& 66.96
& 70.25
& 69.78 \\

Qwen3-VL-8B-Thinking
& 81.39
& 70.77
& 78.62
& 76.37
& 62.96
& 56.58
& 52.90
& 57.71
& 68.30
& 71.75
& 71.03 \\

Rex-Omni
& 79.27
& 70.41
& 74.84
& 74.32
& 50.71
& 50.94
& 45.95
& 49.74
& 68.72
& 71.48
& 70.39 \\

Groma
& 68.23
& 55.13
& 65.99
& 62.47
& 38.75
& 36.28
& 25.87
& 34.68
& 57.16
& 58.97
& 58.36 \\

WeDetect-Ref
& 82.59
& 74.13
& \underline{82.10}
& 79.22
& 60.68
& 55.45
& 48.26
& 55.43
& 68.39
& 70.81
& 71.39 \\

\midrule
\textbf{CER}
& \textbf{85.07}
& \textbf{81.66}
& \textbf{86.43}
& \textbf{84.27}
& \underline{64.67}
& \underline{60.71}
& \textbf{56.37}
& \underline{60.95}
& \textbf{76.77}
& \textbf{77.71}
& \textbf{78.42} \\
\bottomrule
\end{tabular*}

\caption{Acc@0.5 (\%) by query complexity on compositional REC. We count five semantic condition groups---target, attribute, reference, spatial, and relation---and count repeated conditions of the same type once. \emph{Low}, \emph{Mid}, and \emph{High} denote 1--2, 3, and 4--5 groups, respectively; \emph{All} is the dataset total, and \emph{Overall} is the micro-average over all examples. The best results are highlighted in bold, and the second-best results are underlined. The complexity-level breakdown on Cops-Ref is provided in Appendix~B of the extended version.}
\label{tab:main-comparison}
\end{table*}

\section{Experiments}

\subsection{Experimental Setup}

\paragraph{Datasets and baselines.}
We evaluate on three compositional referring-expression comprehension benchmarks: FineCops-Ref~\cite{liu2024finecops}, Ref-Adv~\cite{dong2026refadv}, and Cops-Ref~\cite{chen2020copsref}. The compared general-purpose MLLMs include Qwen3.6-35B-A3B~\cite{qwen2026qwen36} as a state-of-the-art general-purpose open-source model, together with the 4B and 8B variants of Qwen3-VL-Thinking~\cite{bai2025qwen3vl} to examine reasoning models at different scales. Grounding baselines include the autoregressive Rex-Omni~\cite{jiang2025rexomni}, as well as Groma~\cite{ma2024groma} and WeDetect-Ref (4B version)~\cite{fu2025wedetect}, which follow the proposal-and-selection paradigm. Beyond grounding, we assess our compositional evidence-guided framework on general multimodal understanding benchmarks, including RealWorldQA~\cite{xai2024grok15v}, MMBench~\cite{liu2024mmbench}, and GQA~\cite{hudson2019gqa}. Additional experimental details are provided in Appendix~A of the extended version.

\begin{table*}[t!]
\centering
\begin{minipage}[t]{\textwidth}
\centering
\fontsize{8}{9}\selectfont
\setlength{\tabcolsep}{0.1pt}
\begin{tabular*}{\linewidth}{@{\extracolsep{\fill}}lrrrrrrrrr@{}}
\toprule
& \multicolumn{3}{c}{RealWorldQA} & \multicolumn{3}{c}{MMBench dev} & \multicolumn{3}{c}{GQA test-dev} \\
\cmidrule(lr){2-4}\cmidrule(lr){5-7}\cmidrule(lr){8-10}
Backbone & Direct & +Evid. & $\Delta$ & Direct & +Evid. & $\Delta$ & Direct & +Evid. & $\Delta$ \\
\midrule
Qwen3-VL-4B & 35.16 & 41.18 & +6.02 & 69.81 & 71.54 & +1.73 & 43.99 & 49.95 & +5.96 \\
Gemma-3-4B & 50.33 & 54.12 & +3.79 & 79.46 & 81.57 & +2.10 & 37.49 & 46.04 & +8.55 \\
InternVL3.5-8B & 64.84 & 67.84 & +3.01 & 86.99 & 88.38 & +1.39 & 53.91 & 58.71 & +4.80 \\
LLaVA-OV-2-8B & 70.20 & 73.73 & +3.53 & 88.08 & 89.70 & +1.62 & 56.54 & 58.86 & +2.31 \\
MiniCPM-V-4.6 & 63.79 & 69.15 & +5.36 & 82.61 & 83.83 & +1.22 & 48.07 & 50.01 & +1.94 \\
\bottomrule
\end{tabular*}
\captionof{table}{Transferability of compositional evidence to general multimodal reasoning. Compositional evidence-guided inference consistently improves direct prediction across five MLLM backbones~\cite{gemmateam2025gemma3,wang2025internvl35,an2026llavaonevision2,openbmb2026minicpmv46} and three VQA benchmarks. The $\Delta$ columns report absolute accuracy gains in percentage points. ``+Evid.'' denotes our compositional evidence-guided mechanism.}
\label{tab:vqa-transfer}
\end{minipage}
\end{table*}

\paragraph{Implementation details.}
A large language model executes the text parser, and we adopt the torchvision Faster R-CNN R50-FPN-v2~\cite{ren2015fasterrcnn,lin2017fpn} as the default proposal generator, which is fine-tuned using supervision labels generated by DeepSeek-V4-Pro~\cite{deepseekai2026deepseekv4}. For controlled and fair comparisons, we replace the default proposal generator with WeDetect-Uni~\cite{fu2025wedetect} in specific experiments. During evidence modeling, we employ the 2B and 4B variants of the Qwen3-VL architecture as the lightweight grounding MLLM backbone and LightGBM LambdaRank~\cite{ke2017lightgbm} as the candidate-ranking head. Following the training protocol of WeDetect~\cite{fu2025wedetect}, we conduct supervised adaptation on approximately 484K training images. Further implementation and training details are provided in Appendix~A of the extended version. 

\subsection{Comparison with Baselines}

\begin{figure*}[t]
\centering
\includegraphics[width=\textwidth,height=4.1cm]{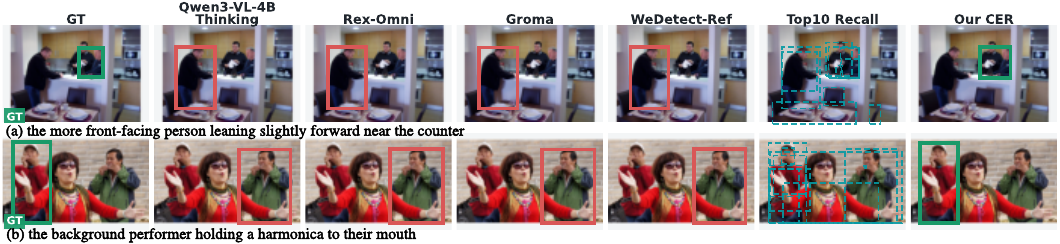}
\caption{Qualitative comparison on Ref-Adv. The first column shows the ground-truth box. Red solid boxes denote baseline predictions, the ten dashed boxes represent the actual top-10 candidates, and the green solid box denotes the final CER prediction.}
\label{fig:qualitative-comparison}
\end{figure*}

\paragraph{Main results.}
As shown in Table~\ref{tab:main-comparison}, CER achieves the strongest results on FineCops and both Cops-Ref splits, improving over the best baseline by 4.97, 7.27, and 4.34 points, respectively, and by 5.52 points in overall micro-average. The gains are generally largest on mid- and high-level queries, supporting the value of condition-wise evidence as compositional complexity grows. On Ref-Adv, CER attains 60.95 overall accuracy, ranking second overall and on the low- and mid-level subsets while achieving the best high-level result (56.37). With a lightweight grounding backbone, CER outperforms every task-specific grounding baseline and both Qwen3-VL-Thinking variants. Figure~\ref{fig:qualitative-comparison} further shows that CER distinguishes the target from semantically similar shortlisted distractors that the baselines select incorrectly. More qualitative examples are provided in Appendix~C of the extended version.

\begin{table}[t!]
\centering
\small
\setlength{\tabcolsep}{4pt}
\begin{tabular}{lrr}
\toprule
Variant & Acc@0.5 & $\Delta$ \\
\midrule
Ours CER & \textbf{60.95} & 0.00 \\
\midrule
\multicolumn{3}{l}{\textit{Coarse Target Discovery}} \\
All proposals & 54.29 & $-$6.66 \\
Higher-recall proposer & 57.53 & $-$3.42 \\
\midrule
\multicolumn{3}{l}{\textit{Condition-Wise Evidence Modeling}} \\
w/o condition-wise reasoning & 57.36 & $-$3.59 \\
w/ partial condition subsets & 57.97 & $-$2.98 \\
w/o query reasoning & 59.54 & $-$1.41 \\
\midrule
\multicolumn{3}{l}{\textit{Candidate Ranking}} \\
LightGBM $\rightarrow$ MLP & 51.49 & $-$9.46 \\
\bottomrule
\end{tabular}
\caption{Component ablation on Ref-Adv, grouped by coarse target discovery, condition-wise evidence modeling, and candidate ranking. Deltas are absolute percentage points relative to CER.}
\label{tab:ablation}
\end{table}

\paragraph{Transfer beyond REC.}
Although the decision rule is configured separately for each backbone--benchmark pair, Table~\ref{tab:vqa-transfer} shows that condition-wise evidence improves all settings, indicating utility beyond REC rather than zero-shot transfer of a universal rule.

\subsection{Ablation Study}

\paragraph{Coarse Target Discovery.}
As shown in Table~\ref{tab:ablation}, retaining all RoIs without target-aware filtering decreases accuracy by 6.66 points, confirming that irrelevant proposals introduce substantial noise. Although augmenting the candidate pool with complementary WeDetect-Uni proposals increases candidate recall from 92.38\% to 97.02\%, it reduces accuracy by 3.42 points, indicating that additional duplicate, partial, and semantically similar boxes can hinder subsequent discrimination. 

\paragraph{Condition-wise evidence.}
Removing condition-wise evidence while retaining and retraining the final ranker decreases performance by 3.59 points, demonstrating its independent contribution. Partial condition subsets also reduce accuracy by 2.98 points, showing that incomplete evidence may omit decisive constraints. Removing holistic query reasoning produces a smaller 1.41-point decline, suggesting that it complements condition-wise evidence by preserving joint semantics.

\begin{table}[!h]
\centering
\small
\setlength{\tabcolsep}{7.5pt}
\begin{tabular}{llrrr}
\toprule
Split & $G$ & Pos.@3 & All@3 & Full@3 \\
\midrule
\multirow{5}{*}{Correct}
& 2   & 86.57 & 64.39 & 45.65 \\
& 3   & 88.77 & 70.04 & 46.65 \\
& 4   & 84.21 & 74.31 & 50.79 \\
& 5   & 78.57 & 70.83 & 35.71 \\
& All & 86.74 & 69.26 & 46.85 \\
\midrule
\multirow{5}{*}{Wrong}
& 2   & 71.66 & 56.73 & 36.36 \\
& 3   & 73.79 & 64.17 & 45.21 \\
& 4   & 76.83 & 68.84 & 47.32 \\
& 5   & 72.73 & 69.57 & 28.57 \\
& All & 74.20 & 63.86 & 43.14 \\
\bottomrule
\end{tabular}
\caption{Condition coverage analysis for \textbf{CER} on Ref-Adv (\%). We assess how comprehensively the final prediction is supported across the conditions. $G$ denotes the number of condition groups. Pos.@3 and All@3 report the proportions of positive conditions and all conditions, respectively, for which the final candidate ranks among the top three. Full@3 reports the proportion of samples for which the final candidate ranks among the top three under each condition.}
\label{tab:explicit-support}
\end{table}

\paragraph{Candidate Ranking.}
Replacing LightGBM LambdaRank with a candidate-level MLP leads to the largest drop of 9.46 points. This result indicates that query-grouped tree ranking is better suited to the heterogeneous evidence representation and the relative comparison among candidates.

\subsection{In-Depth Analysis}

\paragraph{Condition Coverage and Prediction Relevance.}
As shown in Figure~\ref{fig:motivation-coverage}, the full-condition coverage of implicit grounding models decreases as the number of condition groups increases, whereas CER can incorporate structural candidate-wise evidence into the final decision. Table~\ref{tab:explicit-support} further examines the relationship between condition evidence and the final selected candidate. Correct predictions achieve a Pos.@3 of 86.74\%, compared with 74.20\% for incorrect predictions, yielding a gap of 12.54 points; similar trends are observed for All@3 and Full@3. A condition-type breakdown in Appendix~B of the extended version further confirms complete execution across all condition types.

\begin{figure}[h!]
\centering
\includegraphics[width=\columnwidth,height=3.7cm]{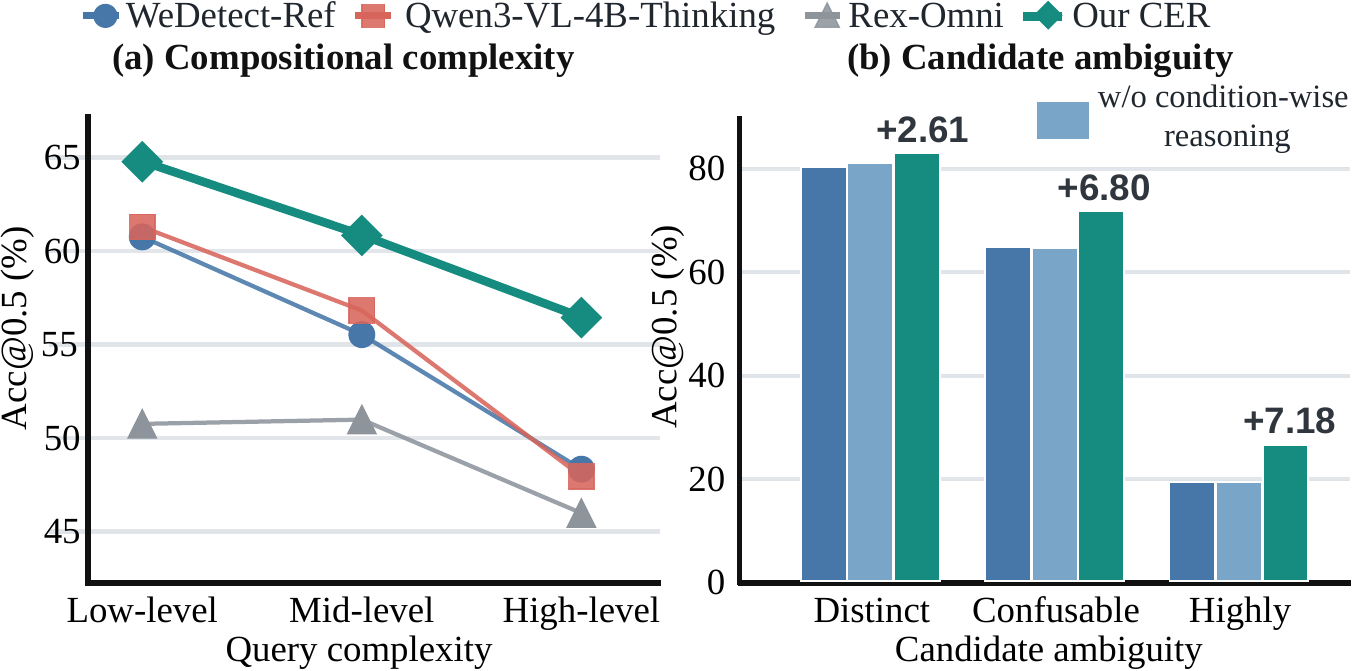}
\caption{Robustness analysis on Ref-Adv. Following Table~\ref{tab:main-comparison}, {Low-level}, {Mid-level}, and {High-level} denote different levels of query complexity. We further evaluate robustness under progressively more ambiguous candidate sets, categorized as {Distinct}, {Confusable}, and {Highly Confusable}. The grouping protocol is provided in Appendix~B of the extended version.}
\label{fig:robustness-analysis}
\end{figure}

\paragraph{Robustness to Query Complexity and Candidate Ambiguity.}
Figure~\ref{fig:robustness-analysis} shows that CER consistently outperforms all baselines as \textbf{query complexity} increases. Compared with WeDetect-Ref, CER achieves an improvement of {8.11} on High-level queries. Moreover, its performance degradation from Low-level to High-level is substantially smaller than that of WeDetect-Ref and Qwen3-VL-4B-Thinking, indicating that condition-wise evidence effectively mitigates the degradation caused by jointly satisfying multiple conditions. To quantify \textbf{candidate-set ambiguity}, we define an ambiguity score that increases when the Top-10 shortlist contains more hard negatives and when the first positive candidate appears at a lower rank. As ambiguity increases, CER's gains over WeDetect-Ref grow from 2.61 to 6.80 and 7.18 points. These results show that CER remains robust as candidate ambiguity increases.

\begin{figure}[t!]
\centering
\includegraphics[width=\columnwidth]{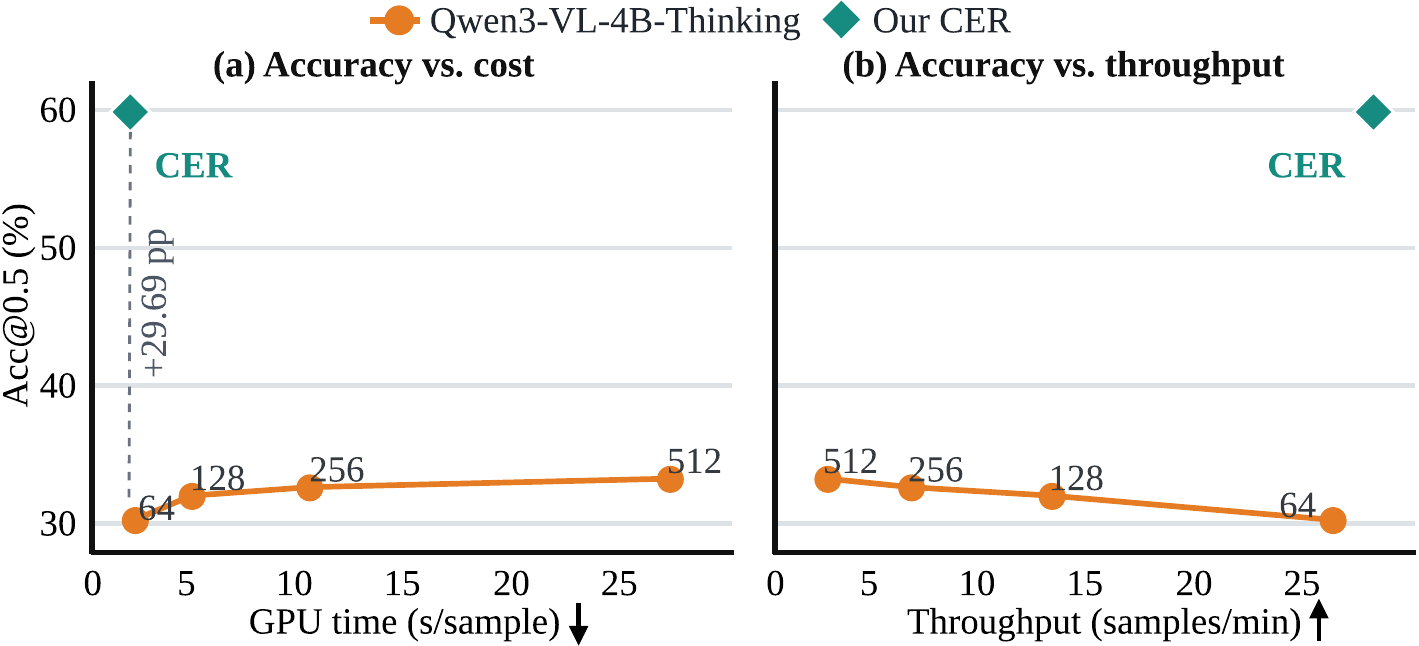}
\caption{Accuracy--efficiency comparison under identical candidate sets, measured by GPU cost and throughput.}
\label{fig:efficiency-pareto}
\end{figure}

\paragraph{Accuracy--Efficiency Trade-off.}
Figure~\ref{fig:efficiency-pareto} compares CER with Qwen3-VL-4B-Thinking under identical candidate sets. CER consistently occupies a superior accuracy--efficiency region, achieving substantially higher accuracy with lower GPU cost and higher throughput than all evaluated Qwen inference settings.

\section{Conclusion}

Complex referring expressions require grounding models to account for multiple interdependent conditions, yet current MLLM-based grounding methods may underuse decisive conditions as query complexity increases. To address this limitation, \method{} transforms complex grounding queries into structured condition-wise evidence and replaces sequential answer generation with evidence-guided candidate ranking for the final decision. Across FineCops and Cops-Ref, \method{} with a lightweight backbone outperforms larger MLLMs, and on Ref-Adv it surpasses both thinking-based baselines. Further analysis shows that its advantage becomes more pronounced as query complexity and candidate ambiguity increase. These results highlight structured evidence-guided ranking as a reliable and efficient paradigm for MLLM-based compositional visual grounding. Ablations show that target-aware shortlisting, condition-wise evidence, and the tree-based ranking head each contribute clearly on Ref-Adv, and condition-wise evidence also improves five MLLM backbones on three general multimodal benchmarks. Several limitations remain. First, \method{} selects only among retained candidates, so its accuracy is bounded by candidate recall. Second, parsing errors, such as missing or mistyped conditions, propagate to the evidence matrix. Third, negated conditions remain harder to verify visually than attribute, spatial, or relational constraints. Future work will jointly optimize parsing, proposal generation, and ranking, and improve negation-aware verification.

\section*{Acknowledgments}
This work was supported by the National Natural Science Foundation of China (Grant Nos.~62506201 and 42606250) and the Key Research and Development and Achievement Transformation Program of Inner Mongolia Autonomous Region (Grant No.~2025YFHH0001).

\bibliography{references}

\ifincludesupplement
\noindent\textbf{Additional implementation details and supplementary results are provided in the appendices, organized as follows.}
\begin{itemize}
    \item \textbf{Appendix A}: Dataset splits, evaluation metrics, implementation settings, the Candidate Evidence Tensor, and the Decision Forest Head.
    \item \textbf{Appendix B}: Definitions and complete protocols for condition complexity, attention coverage, condition support, and candidate ambiguity, together with the complexity-level breakdown on Cops-Ref.
    \item \textbf{Appendix C}: Additional qualitative comparisons and stage-wise correction cases on Ref-Adv.
\end{itemize}

\setcounter{secnumdepth}{0}

\section{Appendix A: Experimental and Implementation Details}
\label{app:implementation}

\subsection{Datasets, Splits, and Metrics}

We evaluate \method{} on three compositional referring-expression comprehension (REC) benchmarks: FineCops-Ref, Ref-Adv, and Cops-Ref. We further examine whether the resulting compositional evidence transfers to general multimodal reasoning on RealWorldQA, MMBench, and GQA. Table~\ref{tab:app-datasets} summarizes the evaluated splits and their roles.

\begin{table*}[t]
\centering
\small
\setlength{\tabcolsep}{5pt}
\begin{tabular}{llrl}
\toprule
Dataset & Split & Examples & Evaluation role \\
\midrule
FineCops-Ref & Full evaluation set & 9,595 & Compositional REC \\
Ref-Adv & Full evaluation set & 1,142 & Adversarial compositional REC \\
Cops-Ref & Validation & 16,524 & Compositional REC \\
Cops-Ref & Test & 12,582 & Compositional REC \\
RealWorldQA & Test & Official split & General visual question answering \\
MMBench & Development & Official split & General multimodal understanding \\
GQA & Test-dev & Official split & Compositional visual reasoning \\
\bottomrule
\end{tabular}
\caption{Datasets and evaluation splits. Exact example counts are shown for the four compositional REC splits used in the main comparison.}
\label{tab:app-datasets}
\end{table*}

For all REC experiments, we report Acc@0.5: a prediction is correct when the intersection-over-union (IoU) between the predicted and ground-truth boxes is at least 0.5. The overall score in the main comparison is the micro-average over all evaluated compositional REC examples. The general multimodal benchmarks follow their official answer normalization and accuracy protocols.

We measure query complexity using five semantic condition groups: target, attribute, reference, spatial, and relation. Repeated conditions of the same type are counted once. Low-, mid-, and high-level expressions contain 1--2, 3, and 4--5 groups, respectively.

\subsection{Model Components and Training Setup}

Table~\ref{tab:app-components} gives the principal implementation choices. The semantic parser can be instantiated with a general-purpose large language model, such as Qwen3.6-35B-A3B~\cite{qwen2026qwen36}, Qwen3-8B~\cite{yang2025qwen3}, or DeepSeek-V4-Pro~\cite{deepseekai2026deepseekv4}, each of which can complete this text-only parsing. It converts each expression into a target phrase and a typed condition set, but makes no visual decision. We use torchvision Faster R-CNN R50-FPN-v2 as the default region proposer. The proposer is fine-tuned with supervision generated by DeepSeek-V4-Pro. In controlled experiments, WeDetect-Uni replaces the default proposer to isolate the effect of candidate construction.

\begin{table}[t]
\centering
\small
\setlength{\tabcolsep}{4pt}
\begin{tabular}{lp{0.60\columnwidth}}
\toprule
Component & Main configuration \\
\midrule
Semantic parser & LLM (e.g., Qwen3.6-35B-A3B, Qwen3-8B, or DeepSeek-V4-Pro); text-only decomposition \\
Region proposer & Faster R-CNN R50-FPN-v2 \\
Evidence backbone & Qwen3-VL architecture (2B/4B) \\
Initial proposals & $M=100$ \\
Target shortlist & $K=10$ \\
Ranking head & LightGBM LambdaRank \\
Visual adaptation & Supervised adaptation on approximately 484K training images \\
\bottomrule
\end{tabular}
\caption{Principal implementation configuration.}
\label{tab:app-components}
\end{table}

Condition-wise and full-query evidence are modeled with a lightweight Qwen3-VL-architecture backbone (2B/4B variants). Following the supervised adaptation protocol of WeDetect, the visual grounding components are adapted on approximately 484K training images. The condition branch learns candidate compatibility under isolated constraints, whereas the full-query branch preserves the joint semantics of the complete referring expression. Both branches produce continuous candidate evidence; no candidate is hard-deleted during evidence modeling.

\subsection{Candidate Evidence Tensor}

Given an image $I$ and expression $q$, the parser produces a target phrase $q_t$ and a typed condition set
\begin{equation}
    D(q)=(q_t,\mathcal{C}), \qquad
    \mathcal{C}=\{(u_j,\tau_j,\pi_j)\}_{j=1}^{J},
\end{equation}
where $u_j$, $\tau_j$, and $\pi_j$ denote the condition query, semantic type, and polarity, respectively. The target phrase first scores the $M=100$ proposals, retaining a target-aware shortlist $\mathcal{B}_K$ of $K=10$ candidates.

For each condition query $u_j$, the evidence backbone receives the image, the $K$ candidate-specific object tokens, and the instruction
\begin{quote}
\small\ttfamily
Please detect ``$\{u_j\}$'' in the image.
\end{quote}
After $N$ Transformer blocks, we extract the final latent state $\mathbf{z}_j$ and map it to the $K$ candidate scores through a fully connected projection $\psi(\cdot)$:
\begin{equation}
    \mathbf{e}_{:j}=\psi(\mathbf{z}_j)
    =[e_{1j},\ldots,e_{Kj}]^{\top}\in\mathbb{R}^{K}.
\end{equation}
Repeating this operation for all conditions yields the candidate--condition evidence matrix
\begin{equation}
    \mathbf{E}=[e_{ij}]\in\mathbb{R}^{K\times J}.
\end{equation}
Each row describes one candidate across all conditions, while each column compares all candidates under one condition. Because evidence scales may differ across prompts, scores are normalized independently within each condition:
\begin{equation}
    \bar e_{ij}=\frac{e_{ij}-\mu_j}{\sigma_j+\epsilon},
\end{equation}
where $\mu_j$ and $\sigma_j$ are computed over the $K$ candidates for condition $u_j$.

The same reasoning pipeline is applied to the complete expression $q$, producing holistic evidence $\mathbf{h}=[h_1,\ldots,h_K]^{\top}$. For each candidate $b_i$, the variable-sized evidence set
\begin{equation}
    \mathcal{E}_i=\left\{(\bar e_{ij},\tau_j,\pi_j)\right\}_{j=1}^{J}
\end{equation}
is converted into a fixed-dimensional, type-aligned representation $\mathbf{a}_i=\mathcal{A}(\mathcal{E}_i)$. The aggregation operator extracts the minimum, mean, maximum, candidate rank, and high-confidence support over all conditions and within each semantic type. The resulting candidate representation combines $\mathbf{a}_i$ with $h_i$; stacking all $K$ representations forms the Candidate Evidence Tensor used by the final ranking head. Type-aligned aggregation prevents a decisive spatial or relational constraint from being obscured by averaging unrelated high-scoring conditions.

\subsection{Decision Forest Head}

We use LightGBM LambdaRank as the Decision Forest Head. The $K$ candidates associated with one expression form a ranking group. Candidates with IoU$\geq0.5$ receive positive relevance, and all remaining candidates receive negative relevance. The ranking objective is
\begin{equation}
\begin{aligned}
    \mathcal{L}_{\mathrm{rank}}
    ={}&\sum_q\sum_{(i,k)\in\Omega_q}
    \Delta\mathrm{NDCG}_{ik} \\
    &\log\!\left(1+\exp[-F(\mathbf{x}_i)+F(\mathbf{x}_k)]\right),
\end{aligned}
\end{equation}
where $\Omega_q$ contains positive--negative candidate pairs for query $q$, and $\Delta\mathrm{NDCG}_{ik}$ emphasizes exchanges that affect the top of the ranking. Our main configuration uses query-wise grouping, an NDCG-oriented LambdaRank objective, and a fixed random seed. At inference, the final box is
\begin{equation}
    b^*=\arg\max_{b_i\in\mathcal{B}_K}F(\mathbf{x}_i).
\end{equation}

\FloatBarrier
\section{Appendix B: Analysis Definitions and Complete Diagnostics}
\label{app:analysis}

\subsection{Condition Taxonomy and Complexity Groups}

Table~\ref{tab:app-condition-types} defines the condition taxonomy used by \method{}. The complexity analysis uses the five basic semantic groups---target, attribute, reference, spatial, and relation. Ordinal cues are assigned to the spatial family, superlatives to the attribute family, and negation changes the polarity of its associated condition rather than introducing a separate complexity group.

\begin{table*}[t]
\centering
\small
\setlength{\tabcolsep}{5pt}
\renewcommand{\arraystretch}{1.05}
\begin{tabular}{
    p{0.13\textwidth}
    p{0.56\textwidth}
    p{0.20\textwidth}
}
\toprule
Condition type &
Definition and representative cues &
Complexity treatment \\
\midrule
Target &
Core referred category or head noun &
Independent group \\

Attribute &
Color, size, material, appearance, or state &
Independent group \\

Reference &
Object used to locate or disambiguate the target &
Independent group \\

Spatial &
Left/right, above/below, between, inside/outside, and relative position &
Independent group \\

Relation &
Holding, wearing, riding, facing, attached to, and other object relations &
Independent group \\

Ordinal &
First, second, third, and related ordering constraints &
Mapped to spatial \\

Superlative &
Largest, smallest, closest, farthest, and related comparisons &
Mapped to attribute \\

Negative &
Not, without, no, and other exclusion constraints &
Polarity modifier \\
\bottomrule
\end{tabular}
\caption{Condition taxonomy used for structural evidence modeling and query-complexity analysis.}
\label{tab:app-condition-types}
\end{table*}

Repeated occurrences of one semantic type count once. The resulting distribution is reported in Table~\ref{tab:app-complexity-distribution}.

\begin{table}[!ht]
\centering
\small
\setlength{\tabcolsep}{4pt}
\begin{tabular}{lrrr}
\toprule
Dataset & Low & Mid & High \\
\midrule
FineCops-Ref & 2,499 & 3,626 & 3,470 \\
Ref-Adv & 351 & 532 & 259 \\
Cops-Ref val & 864 & 5,095 & 10,565 \\
Cops-Ref test & 406 & 3,929 & 8,247 \\
\bottomrule
\end{tabular}
\caption{Numbers of low- (1--2), mid- (3), and high-level (4--5 groups) expressions.}
\label{tab:app-complexity-distribution}
\end{table}

\subsection{Complexity-Level Results on Cops-Ref}
Table~\ref{tab:copsref-breakdown} reports the Low-, Mid-, and High-level accuracy on the Cops-Ref validation and test splits, complementing the split-level results in Table~\ref{tab:main-comparison}.

\begin{table*}[t]
\centering
\scriptsize
\setlength{\tabcolsep}{3.1pt}
\begin{tabular*}{\textwidth}{@{\extracolsep{\fill}}lrrrrrrrrr@{}}
\toprule
& \multicolumn{4}{c}{Cops-Ref val}
& \multicolumn{4}{c}{Cops-Ref test}
& \multirow{2}{*}{Overall} \\
\cmidrule(lr){2-5}\cmidrule(lr){6-9}
Method
& Low-level & Mid-level & High-level & All
& Low-level & Mid-level & High-level & All
& \\
\midrule
Qwen3.6-35B-A3B
& 54.05
& \underline{69.05}
& \underline{70.98}
& \underline{69.50}
& 67.49
& \underline{72.82}
& \underline{73.92}
& \underline{73.37}
& \underline{72.90} \\

Qwen3-VL-4B-Thinking
& 54.63
& 66.61
& 68.13
& 66.96
& 69.21
& 70.83
& 70.03
& 70.25
& 69.78 \\

Qwen3-VL-8B-Thinking
& 54.75
& 68.69
& 69.22
& 68.30
& 67.98
& 72.61
& 71.53
& 71.75
& 71.03 \\

Rex-Omni
& 53.70
& 68.87
& 69.87
& 68.72
& 68.97
& 71.01
& 71.82
& 71.48
& 70.39 \\

Groma
& 48.38
& 58.49
& 57.24
& 57.16
& 59.61
& 60.55
& 58.18
& 58.97
& 58.36 \\

WeDetect-Ref
& \underline{58.33}
& 66.95
& 69.90
& 68.39
& \underline{69.95}
& 70.17
& 71.15
& 70.81
& 71.39 \\

\midrule
\textbf{CER}
& \textbf{64.93}
& \textbf{76.92}
& \textbf{77.67}
& \textbf{76.77}
& \textbf{75.12}
& \textbf{77.91}
& \textbf{77.74}
& \textbf{77.71}
& \textbf{78.42} \\
\bottomrule
\end{tabular*}
\caption{Acc@0.5 (\%) by query complexity on the Cops-Ref validation and test splits. Complexity levels follow Table~\ref{tab:main-comparison}, and \emph{Overall} is the micro-average over all examples of the four evaluation sets. The best results are highlighted in bold, and the second-best results are underlined.}
\label{tab:copsref-breakdown}
\end{table*}

\subsection{Attention Coverage@0.10 Protocol}

The attention diagnostic measures whether the final grounding decision distributes attention across all conditions in the original query. Let $T_g$ be the original-query token set associated with a present condition group $g$. We average attention over the selected Transformer layer, attention heads, and final grounding decision tokens to obtain token-level attention $a_t$. The attention mass and normalized share of group $g$ are
\begin{equation}
    m_g=\sum_{t\in T_g}a_t, \qquad
    s_g=\frac{m_g}{\sum_{g'\in G_q}m_{g'}},
\end{equation}
where $G_q$ contains the condition groups present in query $q$. A group is covered when $s_g\geq0.10$, and an expression satisfies Full Coverage@0.10 only when every group in $G_q$ is covered.

For Qwen3-VL-4B-Thinking, the model receives a 128-token reasoning budget before producing the final coordinate answer. Attention is measured from the final grounding decision tokens to condition tokens in the original query; repeated condition mentions generated during reasoning are excluded. For direct grounding models, we analogously use their final model-specific grounding decision tokens. This protocol yields a comparable text-condition coverage diagnostic across different output interfaces.

\subsection{Condition-Type Execution and Support}

The main paper reports evidence--decision alignment by exact condition-group count. Table~\ref{tab:app-type-support} provides the complementary type-level breakdown. Explicit execution indicates whether a parsed condition is evaluated by the visual evidence module, whereas Support@3 indicates whether the final selected candidate is among the three highest-scoring candidates under that condition.

\begin{table}[!ht]
\centering
\small
\setlength{\tabcolsep}{5pt}
\begin{tabular}{lrr}
\toprule
Condition type & Execution & Support@3 \\
\midrule
Attribute & 100.00 & 85.90 \\
Spatial & 100.00 & 89.68 \\
Relation & 100.00 & 83.33 \\
Ordinal & 100.00 & 100.00 \\
Superlative & 100.00 & 90.24 \\
Negative & 100.00 & 7.04 \\
\bottomrule
\end{tabular}
\caption{Condition-type execution and Support@3 among final-correct predictions (\%).}
\label{tab:app-type-support}
\end{table}

All parsed condition types are explicitly evaluated. Attribute, spatial, relation, ordinal, and superlative conditions obtain strong candidate-level support. Negative conditions are substantially more difficult, identifying polarity-sensitive visual verification as the principal limitation of the current model.

\subsection{Candidate Ambiguity Protocol}

Candidate ambiguity characterizes how strongly distractors compete with a positive candidate in the top-10 shortlist. Let $H_5$ denote the number of hard negatives among the first five shortlisted candidates, $V_{10}$ the number of negative candidates in the top ten that nevertheless receive positive condition evidence, and $r^+$ the one-based rank of the first positive candidate. We define
\begin{equation}
    A=H_5+0.5V_{10}+0.25\max(0,r^+-1).
\end{equation}
The three terms capture distractor density near the top of the shortlist, partial-condition support for incorrect regions, and the depth at which a valid candidate first appears. Based on $A$, Ref-Adv is partitioned into the three subsets in Table~\ref{tab:app-ambiguity}.

Ground-truth overlap is used only to define positives and negatives for this post-hoc diagnostic. The ambiguity score is not an input to \method{} and does not affect inference.

\begin{table}[!ht]
\centering
\small
\setlength{\tabcolsep}{3pt}
\begin{tabular}{lcc}
\toprule
Subset & Interval & $N$ \\
\midrule
Distinct & $A\leq5.25$ & 383 \\
Confusable & $5.25<A\leq6.50$ & 397 \\
Highly conf. & $A>6.50$ & 362 \\
\bottomrule
\end{tabular}
\caption{Candidate-ambiguity partition used in the robustness analysis.}
\label{tab:app-ambiguity}
\end{table}

% \FloatBarrier
\section{Appendix C: Additional Qualitative Results}
\label{app:qualitative}

\begin{figure*}[t!]
    \centering
    \includegraphics[width=\textwidth]{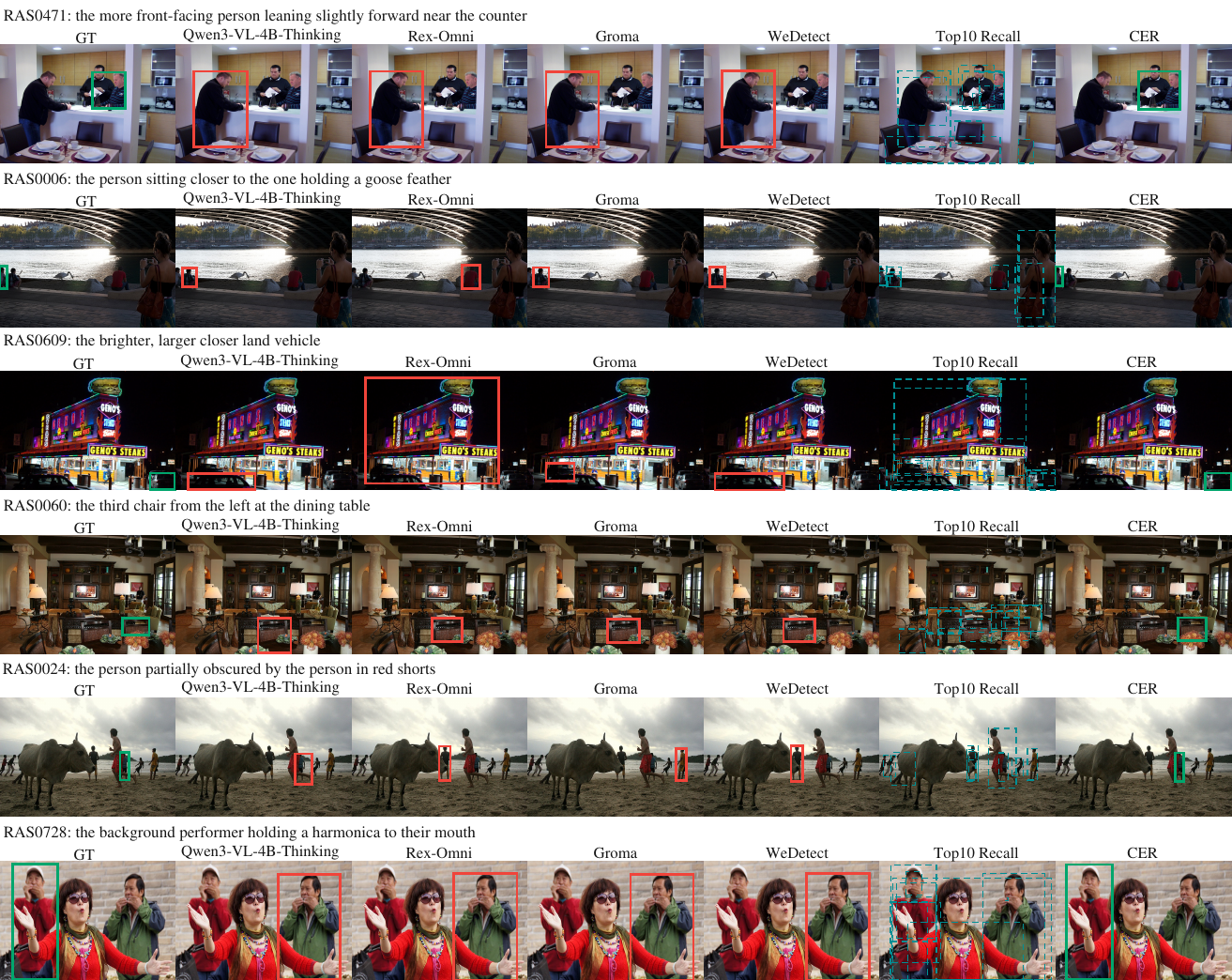}
    \caption{Additional qualitative comparisons on Ref-Adv. From top to bottom, the queries test viewpoint and relation composition (RAS0471), reference-based proximity (RAS0006), comparative attributes and depth (RAS0609), ordinal spatial reasoning (RAS0060), partial occlusion relative to a reference person (RAS0024), and an object--person interaction (RAS0728). The correct region is retained by the top-10 shortlist in every case and is selected only after compositional evidence-guided ranking.}
    \label{fig:app-qualitative-six}
\end{figure*}

\subsection{Additional Successful Examples}

Figure~\ref{fig:app-qualitative-six} presents six successful Ref-Adv examples selected from the final prediction set for qualitative analysis. These examples satisfy a common diagnostic pattern: Qwen3-VL-4B-Thinking, Rex-Omni, Groma, and WeDetect all select an incorrect region, whereas \method{} identifies the ground-truth target. From left to right, the columns show the ground-truth annotation, predictions from the four comparison systems, the actual target-aware top-10 shortlist, and the final prediction of \method{}. Green boxes indicate the ground truth or a correct final prediction, red boxes indicate incorrect baseline predictions, and dashed boxes visualize all candidates retained after target-oriented shortlisting. Importantly, the shortlist panel is not itself a final prediction; it shows the candidate space available to the subsequent evidence-based discrimination stage.

The six examples cover complementary forms of compositional ambiguity. RAS0471 requires jointly resolving viewpoint, body posture, and proximity to the counter. The comparison systems are attracted to the visually dominant foreground person, although this person does not satisfy the complete description. RAS0006 involves a relational chain: the model must first identify the person holding a goose feather and then select the person sitting closer to that reference individual. A direct target-category match is therefore insufficient. RAS0609 combines three comparative properties---brightness, relative size, and depth---whose meanings depend on the other vehicles in the scene rather than on an isolated object appearance.

RAS0060 tests ordinal spatial reasoning by referring to the third chair from the left. The candidate chairs have similar appearances, making the ordering constraint essential for disambiguation. RAS0024 requires reasoning about partial occlusion relative to the person in red shorts; recognizing a person alone does not determine which instance is described. Finally, RAS0728 distinguishes multiple performers through a fine-grained object--person interaction, namely holding a harmonica to the mouth. The comparison systems frequently select the more visually salient performer, while \method{} favors the candidate supported by the specified interaction.

Together, these examples reveal a recurring limitation of holistic grounding: a model may respond strongly to the target category or one salient condition while failing to enforce the remaining constraints jointly. In contrast, \method{} retains multiple plausible regions and represents each candidate through condition-wise and holistic evidence before making the final decision. The examples are intended as diagnostic case studies rather than an unbiased estimate of failure frequency; they illustrate how explicit compositional evidence resolves several distinct sources of ambiguity.

\subsection{Stage-Wise Correction Cases}

The shortlist and final-prediction columns further reveal how errors are corrected across stages. We regard a shortlisted region as a positive candidate when its IoU with the ground-truth box is at least 0.5. For RAS0471, RAS0609, and RAS0728, WeDetect ranks an incorrect distractor first, whereas the first positive candidate appears at ranks 4, 3, and 2 in the target-aware shortlist, respectively. Thus, target-oriented shortlisting successfully preserves a recoverable target, but the correct region is not yet ranked first. Candidate construction improves the opportunity for recovery without, by itself, resolving the compositional query.

RAS0471 provides the most difficult of the three trajectories. The positive candidate is retained only at rank 4 because several person proposals match the target category and possess stronger holistic saliency. Condition-wise evidence concerning viewpoint, posture, and proximity is therefore required to suppress the foreground distractor. In RAS0609, the correct vehicle appears at rank 3; its identification depends on comparing brightness, size, and depth across multiple vehicle candidates. For RAS0728, the positive performer is already ranked second, but the first-ranked person is visually more prominent. Evidence for the harmonica-to-mouth interaction reverses this local ordering.

The Decision Forest Head receives the Candidate Evidence Tensor of each shortlisted region, including condition-wise support, holistic query evidence, shortlist information, and geometric cues. It then performs query-wise candidate ranking and promotes the retained positive candidates to the final top position. No new region is introduced after shortlisting. Consequently, the observed correction can be attributed to improved candidate discrimination rather than increased proposal recall.

These trajectories clarify the distinct responsibilities of the major components. Candidate construction determines whether a recoverable target remains available; explicit condition-wise evaluation determines how well each retained candidate satisfies the parsed constraints; and the Decision Forest Head integrates this evidence to produce the final ordering. The three cases therefore provide concrete evidence that the gain of \method{} is not explained solely by generating more proposals. Instead, the method converts candidate recall into correct localization through structured, evidence-guided reranking.

\FloatBarrier

\fi
\end{document}